\documentclass[final,5p,twocolumn]{elsarticle}

\usepackage{lmodern}
\makeatletter
\newenvironment{resultdisplay}[1]{\par\begingroup\def\@captype{#1}\centering}{\par\endgroup}
\makeatother
\usepackage{amsmath,amssymb}
\usepackage{array,booktabs}
\usepackage{graphicx}
\usepackage[above]{placeins}
\usepackage{stfloats}
\usepackage[hidelinks]{hyperref}

\biboptions{sort&compress}
\journal{Neurocomputing}

\makeatletter
\renewcommand{\emailauthor}[2]{%
  \stepcounter{ead}%
  \g@addto@macro\@elseads{%
    \let\corref\@gobble
    \eadsep\mbox{\texttt{#1} (#2)}%
    \def\eadsep{\unskip,\space}}}
\let\LRFMixer@printFirstPageNotes\printFirstPageNotes
\renewcommand{\printFirstPageNotes}{%
  \begingroup
    \let\@elseads\@empty
    \LRFMixer@printFirstPageNotes
  \endgroup}
\myfooterfont{\normalfont\footnotesize}
\myfooter[L]{%
  \parbox[t]{\textwidth}{%
    \footnotesize\raggedright
    \textit{Email addresses: }\@elseads
  }%
}
\makeatother

\makeatletter
\newcommand{\datasetcaptionstyle}{%
  \long\def\@makecaption##1##2{%
    {\raggedright\footnotesize\noindent\textbf{##1}\par
     \nobreak\vskip1pt\noindent##2\par}%
    \nobreak\vskip3pt}}
\makeatother

\newcommand{\comparisonlabels}{%
  \begingroup\fontsize{6.4}{7.5}\selectfont
  \makebox[\linewidth][c]{%
    \makebox[.1\linewidth][c]{Image}%
    \makebox[.1\linewidth][c]{RestorMixer}%
    \makebox[.1\linewidth][c]{MambaVision}%
    \makebox[.1\linewidth][c]{CrackMamba}%
    \makebox[.1\linewidth][c]{SCSegamba}%
    \makebox[.1\linewidth][c]{DeepCrackAT}%
    \makebox[.1\linewidth][c]{MixerCSeg}%
    \makebox[.1\linewidth][c]{CT-CrackSeg}%
    \makebox[.1\linewidth][c]{\textbf{LRFMixer}}%
    \makebox[.1\linewidth][c]{GT}%
  }\par\endgroup}

\begin{document}
\begin{frontmatter}

\title{LRFMixer: Efficient Crack Segmentation via Global Modeling and Frequency-Aware Detail Enhancement}

\author[aff:cs]{Lei Zhong}
\ead{202405567015@smail.xtu.edu.cn}
\author[aff:math]{Jiaming Cheng}
\ead{202405755834@smail.xtu.edu.cn}
\author[aff:cs]{Yuxuan Xie}
\ead{202405566220@smail.xtu.edu.cn}
\author[aff:entrepreneurship]{Yuhao Huang}
\ead{202405577431@smail.xtu.edu.cn}
\author[aff:automation]{Geqing Ma}
\ead{202405578231@smail.xtu.edu.cn}
\author[aff:entrepreneurship]{Sichen Guo}
\ead{202405550419@smail.xtu.edu.cn}
\author[aff:cs]{Fanfei Zou}
\ead{202505250307@smail.xtu.edu.cn}
\author[aff:ai]{Chengjun Wang\corref{cor1}}
\ead{chengjunwang@xtu.edu.cn}
\nonumnote{This work was supported in part by the National Natural Science
Foundation of China under Grant 42601660, in part by the Education
Department of Hunan Province under Grant 240059, in part by the
Department of Science and Technology of Hunan Province under Grant
2025JJ60252, and in part by the Guangdong Basic and Applied Basic
Research Foundation under Grant 2024A1515010872.}
\cortext[cor1]{Corresponding author.}

\affiliation[aff:cs]{organization={School of Computer Science, Xiangtan University},
                    city={Xiangtan},
                    state={Hunan},
                    postcode={411105},
                    country={China}}
\affiliation[aff:math]{organization={School of Mathematics and Computational Science, Xiangtan University},
                      city={Xiangtan},
                      state={Hunan},
                      postcode={411105},
                      country={China}}
\affiliation[aff:entrepreneurship]{organization={School of Entrepreneurship, Xiangtan University},
                                  city={Xiangtan},
                                  state={Hunan},
                                  postcode={411105},
                                  country={China}}
\affiliation[aff:automation]{organization={School of Automation and Electronic Information, Xiangtan University},
                            city={Xiangtan},
                            state={Hunan},
                            postcode={411105},
                            country={China}}
\affiliation[aff:ai]{organization={School of Artificial Intelligence and Statistics, Xiangtan University},
                    city={Xiangtan},
                    state={Hunan},
                    postcode={411105},
                    country={China}}

\begin{abstract}
Accurate crack segmentation requires both long-range contextual modeling and
fine-grained spatial representations. However, dense global attention
introduces substantial computational overhead, while progressive
downsampling weakens the spatial details of slender cracks. Moreover,
indiscriminate frequency enhancement may amplify irrelevant background
textures. To address these challenges, we propose LRFMixer, an efficient
dual-path crack segmentation network that integrates stage-wise attention
compression with semantic-guided frequency modulation. Specifically, an
Efficient Multi-Scale Semantic Modeling (EMSM) path aggregates similar
spatial tokens into representative keys and values in shallow stages while
preserving all query positions, and employs low-rank projections in deeper
stages to reduce projection redundancy. A Semantic-Guided Frequency-Aware
Detail Enhancement (SGFDE) path decomposes full-resolution detail features
into complementary low- and high-frequency components and independently
modulates their contributions using multiscale semantic context before
residual fusion. Extensive experiments on DeepCrack, Crack500, CrackMap, and
PaveCrack1300 demonstrate that LRFMixer outperforms seven competing methods
across all evaluated segmentation metrics, achieving mIoU scores of 93.72\%,
80.72\%, 82.11\%, and 82.18\%, respectively. Ablation studies show that
SGFDE alone improves mIoU by 1.80 and 2.66 percentage points on DeepCrack
and CrackMap, respectively. LRFMixer requires only 2.05 million parameters and 8.94 GFLOPs, representing
reductions of 19.29\% and 89.25\%, respectively, compared with MixerCSeg.
These results demonstrate the effectiveness of LRFMixer in balancing
segmentation accuracy and computational efficiency.
Our code is available at \url{https://github.com/LRFMixer/LRFMixer}.
\end{abstract}

\begin{keyword}
Crack segmentation \sep
Efficient attention \sep
Selective feature aggregation \sep
Low-rank projection \sep
Frequency modulation \sep
Semantic guidance \sep
Pavement inspection
\end{keyword}

\end{frontmatter}

\setlength{\abovedisplayskip}{6pt plus 2pt minus 2pt}
\setlength{\belowdisplayskip}{6pt plus 2pt minus 2pt}
\setlength{\abovedisplayshortskip}{2pt plus 1pt}
\setlength{\belowdisplayshortskip}{4pt plus 1pt minus 1pt}

\section{Introduction}
\label{sec:introduction}

\begin{figure}[!t]
\centering
\includegraphics[trim={85.50bp 28.88bp 70.00bp 11.50bp},clip,width=\columnwidth]{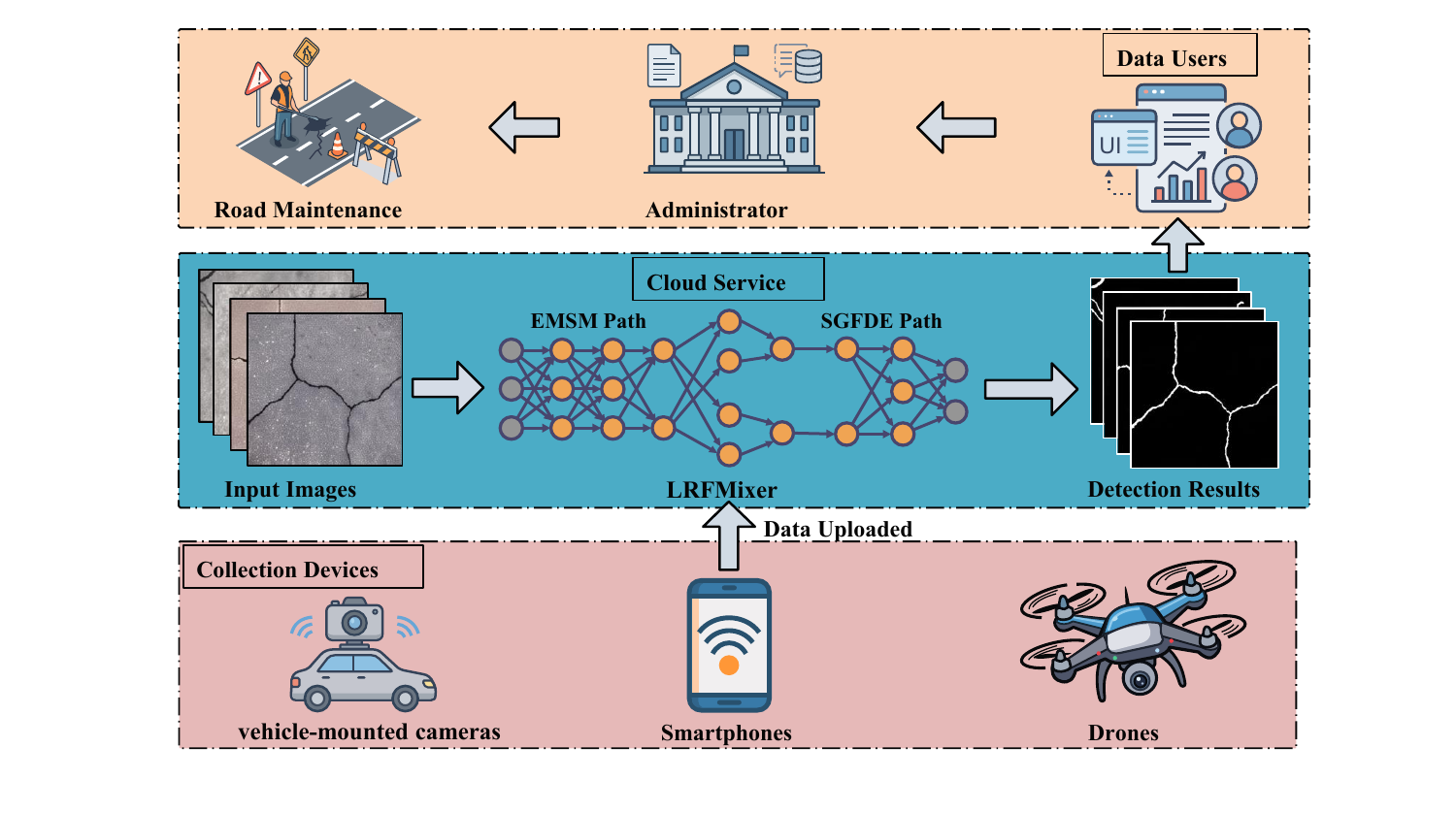}
\caption{Illustrative road inspection workflow using LRFMixer for crack segmentation.}
\label{fig:inspection-workflow}
\end{figure}

Precise crack segmentation depends on resolving slender structures
against complex surface textures in roads, bridges, and concrete
infrastructure. Crack growth under repeated traffic loads and
environmental exposure can compromise structural integrity and
transportation safety. Reliable inspection and timely maintenance are
therefore important for extending the service life of infrastructure.
Manual inspection is labor-intensive, time-consuming, and sensitive to
subjective judgment. Vehicle-mounted cameras and unmanned aerial
vehicles (UAVs) support image-based inspection, with automated crack
segmentation providing pixel-level information for damage
assessment~\cite{yang2022ccsnet,ma2026wpcracknet}.
Fig.~\ref{fig:inspection-workflow} illustrates the corresponding road
inspection workflow.

Deep learning methods combine local appearance cues with contextual
representations for crack segmentation. Convolutional neural networks
(CNNs) learn local crack textures and hierarchical
features~\cite{zhang2016roadcrack,cha2017crack,liu2019deepcrack,yang2020crack500}.
Accurate segmentation of irregular, elongated, and interconnected cracks
also requires modeling dependencies beyond local neighborhoods. Such
context helps relate distant crack segments and distinguish extended
structures from locally similar background patterns. Transformer
architectures introduce self-attention to capture global contextual
information~\cite{liu2021crackformer,tao2023ctcrackseg}. State space
models, particularly Mamba~\cite{gu2023mamba}, provide another mechanism
for long-range feature modeling. CrackMamba and SCSegamba adapt state
space modeling to crack
segmentation~\cite{zuo2024crackmamba,liu2025scsegamba}.
MixerCSeg~\cite{zhao2026mixercseg} combines selective state space
modeling, global attention, and local refinement through global-local
feature decoupling.

Preserving spatial detail while controlling global interaction costs
imposes two coupled demands. Retaining high-resolution features supports
precise localization of narrow cracks, but also increases the number of
spatial tokens processed by attention. Spatial interactions grow
quadratically with token count, making dense attention expensive at high
spatial resolutions. Linear projections add computation and parameters
as channel dimensions increase. Hierarchical encoding progressively
reduces spatial resolution and increases channel width, changing the
relative importance of these costs. Compression should therefore follow
the computational characteristics of each stage while retaining query
positions and the spatial organization of attention outputs. At the same
time, cracks vary substantially in width and orientation, and
progressive downsampling may weaken cues needed to delineate slender
structures. Multiscale fusion and upsampling operate on already
downsampled representations, motivating direct access to details at the
input resolution. Full-resolution features provide complementary spatial
information, but also contain background textures and noise. Simply
increasing detail responses can therefore strengthen both crack-related
cues and irrelevant background structures.

Because crack boundaries and background textures can both produce
high-frequency responses, frequency-based detail enhancement benefits
from semantic guidance. We propose the \textbf{Long-Range and Frequency-Aware Mixer (LRFMixer)}, a dual-path crack
segmentation architecture that couples efficient semantic modeling with
selective full-resolution detail enhancement.

The Efficient Multi-Scale Semantic Modeling (EMSM) path builds on the
hierarchical global-local architecture of
MixerCSeg~\cite{zhao2026mixercseg}. Within this path, representative
feature aggregation combines similar spatial tokens into a compact
key-value sequence while preserving every query position. This keeps
attention outputs spatially aligned for subsequent refinement, while
shortening the key-value sequence reduces the number of attention
interactions. Low-rank projection factorizes wide projection matrices to
reduce projection parameters. The two mechanisms are assigned to shallow
and deep stages, respectively, to address spatial interaction and
projection overhead where each is relatively costly.

Semantic-Guided Frequency-Aware Detail Enhancement (SGFDE) constructs a
lightweight detail path directly from the input image. It decomposes
full-resolution features into complementary low- and high-frequency
components. A controller uses semantic features from EMSM, together with
the frequency features, to generate separate spatial gains for the two
components. These gains jointly regulate overall detail strength and the
balance between frequency components. The coefficients can enhance or
suppress both components simultaneously, without imposing a fixed sum on
their contributions. The resulting detail residual is added to the
activated semantic representation, coupling contextual modeling with
selective spatial refinement.

The main contributions of this work are as follows:
\begin{itemize}
    \item We develop stage-wise attention compression
    within EMSM by combining representative feature
    aggregation and low-rank projection.
    The allocation addresses spatial interaction and
    projection overhead at different stages while
    retaining all query positions for dense prediction.

    \item We design SGFDE to extract full-resolution
    detail features and independently modulate
    complementary frequency components using semantic
    context.
    The formulation supports shared detail scaling
    and frequency-selective correction through
    residual fusion.

    \item We integrate these mechanisms into LRFMixer
    and evaluate the architecture on DeepCrack, Crack500,
    CrackMap, and PaveCrack1300 against seven comparison
    methods.
    LRFMixer achieves the highest scores across all reported
    segmentation metrics, with lower computational cost
    than MixerCSeg.
    Component ablations quantify the effects of individual
    modifications on segmentation accuracy and model complexity.
\end{itemize}

\section{Related Work}
\label{sec:related_work}

\subsection{Deep Learning-Based Crack Segmentation}
\label{sec:related_crack}

Crack segmentation requires local appearance cues and context
across elongated, spatially distributed structures.
Early CNN methods learned patch-level crack appearance
\cite{zhang2016roadcrack,cha2017crack}, while fully convolutional
networks~\cite{long2015fcn} and U-Net~\cite{ronneberger2015unet}
established frameworks for dense prediction.
Holistically-nested edge detection~\cite{xie2015hed},
richer convolutional features~\cite{liu2017rcf}, and the
DeepCrack models~\cite{zou2019deepcrack,liu2019deepcrack}
combined features from multiple network depths to represent
thin structures.
The feature pyramid-based hierarchical boosting network
(FPHBN)~\cite{yang2020crack500} strengthened multiscale
crack representations through feature pyramids and
hierarchical boosting.
For UAV inspection, CCS-Net~\cite{yang2022ccsnet} combined
lightweight feature extraction, multilevel fusion, and
atrous spatial pyramid pooling.

Long-range modeling complements local feature extraction
when crack structures extend across distant image regions.
CrackFormer~\cite{liu2021crackformer} introduced attention
for fine-grained crack detection, while
CT-CrackSeg~\cite{tao2023ctcrackseg} combined convolutional
and Transformer features with boundary-aware refinement.
State space models provide another route to long-range
modeling with linear sequence complexity.
CrackMamba~\cite{zuo2024crackmamba} modeled crack topology,
while SCSegamba~\cite{liu2025scsegamba} emphasized
lightweight, structure-aware feature learning.
MixerCSeg~\cite{zhao2026mixercseg} integrated selective
state space modeling, global attention, and local refinement
through global-local feature decoupling.

LRFMixer builds on the global-local architecture of MixerCSeg
to address attention overhead and fine-detail preservation.
It introduces stage-wise attention compression and a
full-resolution detail path, linking efficient contextual
modeling with selective detail enhancement.

\subsection{Efficient Global Feature Interaction}
\label{sec:related_efficiency}

Standard self-attention~\cite{vaswani2017attention} models
pairwise token relationships, with a computational cost
that grows quadratically with sequence length.
Efficient alternatives reduce spatial interactions through
key-value reduction, local windows, or compact intermediary
representations.
Pyramid Vision Transformer~\cite{wang2021pvt} reduces the
spatial resolution of keys and values, while
Swin Transformer~\cite{liu2021swin} restricts interactions
to shifted local windows.
Agent Attention~\cite{han2024agentattention} aggregates and
redistributes context through a smaller set of intermediary
tokens.

Content-adaptive aggregation offers an alternative to fixed
spatial reduction or window partitioning.
Selective Aggregation Transformer (SAT)~\cite{tran2026sat}
aggregates features according to similarity and density
while retaining the complete query sequence.
This asymmetric formulation reduces key-value interactions
while maintaining the spatial organization of attention
outputs.

Projection compression addresses a different source of
overhead in wide attention layers.
Low-rank factorization has been used to compress and
customize attention-based vision
models~\cite{xiao2023comcat}.

At the architecture level, SegFormer~\cite{xie2021segformer}
combines hierarchical encoding with a lightweight MLP decoder
for multiscale feature fusion.
Hybrid architectures, including
MambaVision~\cite{hatamizadeh2025mambavision} and
MixerCSeg~\cite{zhao2026mixercseg}, combine state space
modeling with attention for contextual feature learning.

Spatial interactions and linear projections impose different
costs as spatial resolution decreases and channel dimensions
increase across encoder stages.
LRFMixer incorporates SAT-inspired representative aggregation
and low-rank projection into the global attention module
of MixerCSeg.
Their allocation across encoder stages follows the changing
balance between spatial interaction and projection costs.

\subsection{Spatial Detail and Frequency-Aware Feature Learning}
\label{sec:related_frequency}

Spatial detail preservation is commonly addressed through
multilevel fusion, sustained high-resolution representations,
or separate spatial and contextual paths.
FPN~\cite{lin2017fpn} combines top-down semantic information
with lateral features, while
DeepLabv3+~\cite{chen2018deeplabv3plus} refines boundaries
after multiscale contextual encoding.
HRNet~\cite{wang2021hrnet} maintains high-resolution features
through repeated exchanges across parallel resolution streams.
BiSeNet~\cite{yu2018bisenet} separates spatial and contextual
processing into two complementary paths.

In crack segmentation, semantic guidance helps combine fine
structural cues with contextual information.
CCS-Net~\cite{yang2022ccsnet} uses multilevel fusion, while
HRSegNet~\cite{li2023hrsegnet} exploits high-resolution
features with semantic guidance.
MixerCSeg~\cite{zhao2026mixercseg} enhances structural features
through direction-guided edge gated convolution and spatial
refinement.
Path-aware attention also couples high-level semantics with
low-level structures in weakly supervised crack
detection~\cite{ma2026wpcracknet}.

Frequency-aware learning provides a complementary way to
process slowly and rapidly varying feature responses.
FcaNet~\cite{qin2021fcanet} forms channel-attention descriptors
from multiple discrete cosine transform components, while
GFNet~\cite{rao2021gfnet} uses Fourier-domain filtering
for global interaction.
FreqFusion~\cite{chen2024freqfusion} uses adaptive low- and
high-pass filtering to improve feature consistency and
boundary localization during multilevel fusion.
In UAV small-object detection, HEdge-MamYOLO combines
high-frequency edge cues with Mamba-based global scanning
to represent small objects in cluttered scenes~\cite{wang2026hedgemamyolo}.
FACS-Net~\cite{joo2026facs} combines frequency-aware crack
segmentation with a topology loss to address spectral bias
in thin-crack prediction.

Both crack boundaries and background textures can produce
high-frequency responses, motivating semantic guidance
for frequency modulation.
LRFMixer extracts full-resolution detail features directly
from the input and separates them into complementary
frequency components.
SGFDE independently modulates the two components using
context from the semantic path.
The resulting detail residual is then fused with the
semantic features.

\section{Methodology}
\label{sec:method}

\subsection{Overview of Architecture}
\label{sec:overall}

\begin{figure*}[!t]
\centering
\includegraphics[trim={20bp 4bp 0bp 12bp},clip,width=0.8\linewidth]{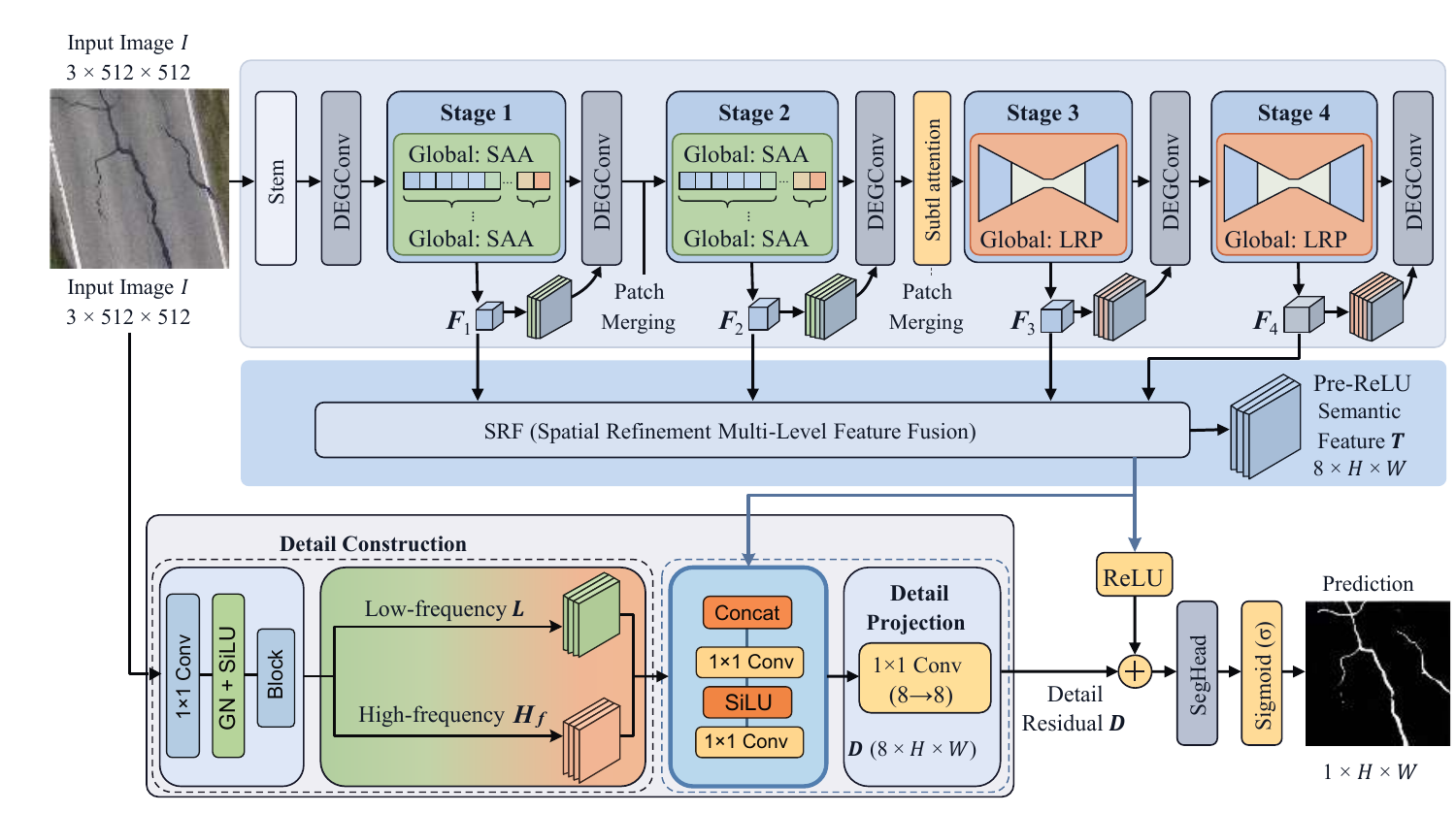}
\caption{Overall architecture of LRFMixer.}
\label{fig:overall}
\label{fig:architecture}
\end{figure*}

LRFMixer comprises a semantic path, Efficient Multi-Scale Semantic Modeling (abbreviated as EMSM), and a
full-resolution detail path, Semantic-Guided Frequency-Aware Detail Enhancement (abbreviated as SGFDE) (Fig.~\ref{fig:overall}).
EMSM generates hierarchical features and fuses them
at the input resolution.
SGFDE uses this semantic representation to modulate
complementary frequency components extracted from the
input image, producing a detail residual.

Given an input image $I\in\mathbb{R}^{3\times H\times W}$,
the two paths and segmentation head are connected as follows:
\begin{equation}
    \begin{aligned}
        T &= \operatorname{EMSM}(I),\\
        D &= \operatorname{SGFDE}(I,T),\\
        U &= \operatorname{ReLU}(T)+D,\\
        z &= \mathcal{H}(U),
    \end{aligned}
    \label{eq:overall}
\end{equation}
Here, $H$ and $W$ denote the input height and width.
The semantic representation $T$, detail residual $D$,
and fused features $U$ belong to
$\mathbb{R}^{d_f\times H\times W}$, where $d_f$ is
the fusion channel dimension.
The segmentation head $\mathcal{H}$ maps $U$ to
pixel-level logits $z\in\mathbb{R}^{1\times H\times W}$.

\subsection{Efficient Multi-Scale Semantic Modeling}
\label{sec:emsm}

\begin{figure*}[!t]
\centering
\includegraphics[
    trim={5bp 2bp 3bp 26bp},
    clip,
    width=0.8\linewidth
]{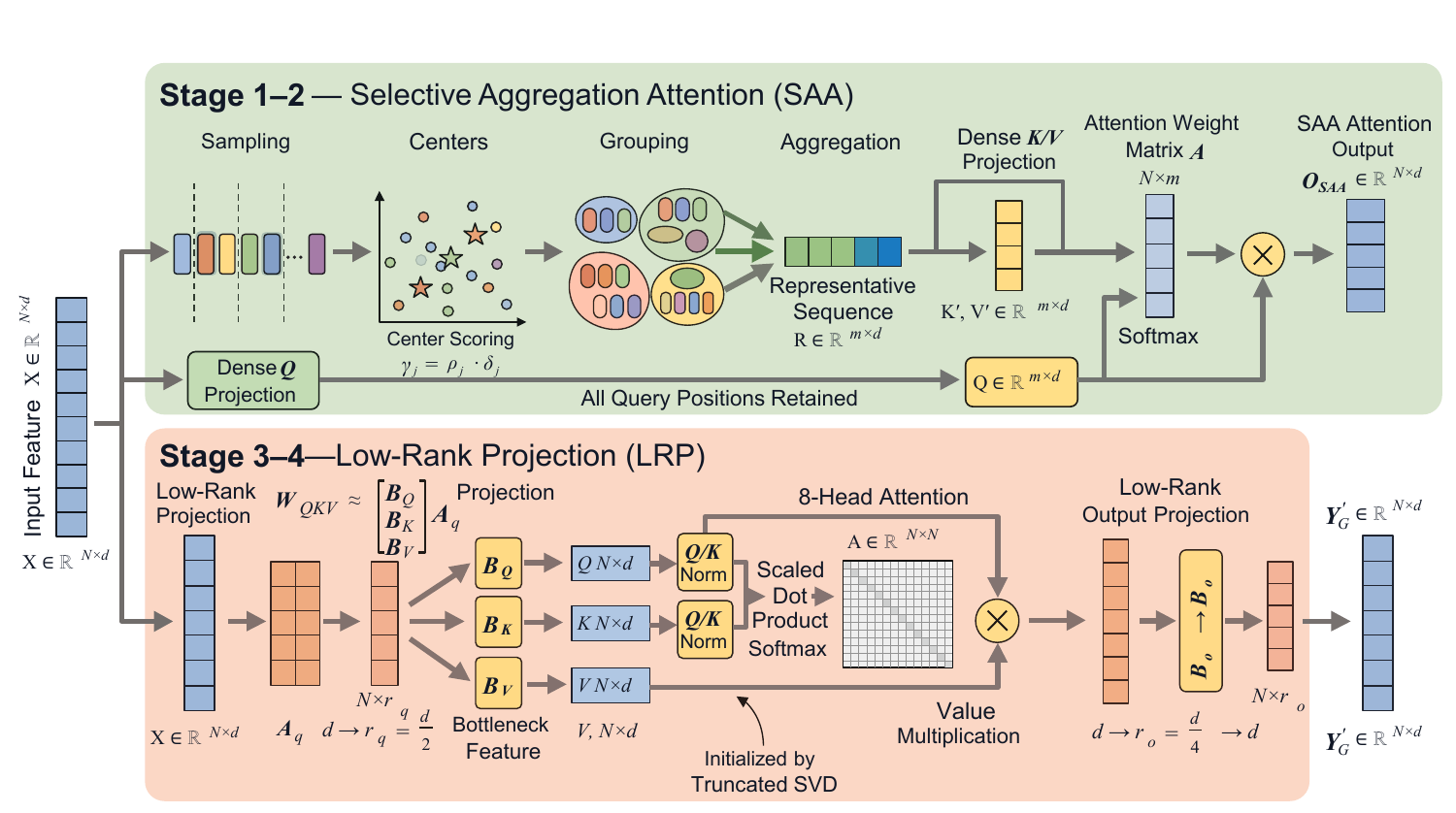}
\caption{Selective aggregation attention (SAA)
and low-rank projection (LRP) in LRFMixer.}
\label{fig:emsm}
\end{figure*}

EMSM constructs hierarchical semantic representations
while reducing the computational overhead of global
feature interactions. As illustrated in
Fig.~\ref{fig:emsm}, we introduce two complementary
mechanisms: Selective Aggregation Attention (SAA),
which reduces spatial redundancy by aggregating similar
tokens into representative keys and values, and
Low-Rank Projection (LRP), which reduces parameter
redundancy in wide linear projections. These mechanisms
are allocated across encoder stages according to their
respective computational bottlenecks.

\paragraph{Hierarchical Semantic Encoding}

We adopt the hierarchical global-local architecture
of MixerCSeg \cite{zhao2026mixercseg} as the semantic
encoder. Given an input image $I$, four successive
encoding stages extract multi-scale features through
TransMixer and Direction-Guided Edge Gated
Convolution (DEGConv):
\begin{equation}
    \begin{aligned}
        X_1 &= \operatorname{Stem}(I),\\
        F_i &= \operatorname{DEGConv}_i
        \left(\operatorname{TransMixer}_i(X_i)\right),\\
        X_{i+1} &= \operatorname{PatchMerge}_i(F_i),
        \quad i<4,
    \end{aligned}
    \label{eq:hierarchical_encoder}
\end{equation}
where $F_i\in\mathbb{R}^{C_i\times H_i\times W_i}$
denotes the output of the $i$-th stage. Patch merging
progressively reduces spatial resolution and increases
the channel dimension.

Within TransMixer, the input feature
$F\in\mathbb{R}^{C\times H_i\times W_i}$ is projected
and split into content and gating representations:
\begin{equation}
    [X,Z]=\operatorname{Linear}
    \left(\operatorname{LN}(F)\right),
\end{equation}
where both $X$ and $Z$ have $2C$ channels.
The content representation is processed by depthwise
convolution and four-direction selective state space
modeling:
\begin{equation}
    Y=\operatorname{SSM}_4
    \left(
        \operatorname{SiLU}
        \left(\operatorname{DWConv}_{3\times3}(X)\right)
    \right),
    \label{eq:ssm}
\end{equation}
where $N=H_iW_i$. Each scanning direction produces
a representation with $2C$ channels. After spatial
realignment and channel-wise concatenation, the
resulting feature is
$Y\in\mathbb{R}^{N\times8C}$.

Following the channel decoupling mechanism of
MixerCSeg, the positive SSM step-size parameters
$\Delta^+$ are used to partition $Y$ into global
and local representations:
\begin{equation}
    \begin{aligned}
        g,l &= f_{\mathrm{index}}(\Delta^+),\\
        Y_G &= \operatorname{Gather}(Y,g),\\
        Y_L &= \operatorname{Gather}(Y,l),
    \end{aligned}
    \label{eq:channel_decoupling}
\end{equation}
where $g$ and $l$ denote the corresponding channel
indices, and
$Y_G,Y_L\in\mathbb{R}^{N\times4C}$.

The global branch captures long-range dependencies
through attention, while the local branch performs
spatial refinement. Their outputs are restored to
the original channel positions and integrated through
directional aggregation and gated projection.
DEGConv further refines direction-sensitive crack
structures using local orientation embeddings derived
from Sobel gradients and orientation histograms.

We retain these global-local modeling and directional
refinement mechanisms, while redesigning the global
attention module to reduce its computational cost.

\paragraph{Analysis of Global Interaction Overhead}

Let
\begin{equation}
    X_G=\operatorname{GN}(Y_G)
    \in\mathbb{R}^{N\times d},
    \qquad d=4C,
\end{equation}
denote the normalized global representation.

Standard multi-head self-attention
\cite{vaswani2017attention} generates queries,
keys, and values through linear projections, followed
by pairwise token interactions and an output projection.
Counting one multiply-accumulate operation as two
floating-point operations (FLOPs), the principal
computational cost is
\begin{equation}
    \mathcal{C}_{\mathrm{base}}
    =
    \underbrace{8Nd^2}_{\mathrm{Projection}}
    +
    \underbrace{4N^2d}_{\mathrm{Interaction}},
    \label{eq:baseline_complexity}
\end{equation}
where the first term corresponds to the QKV and
output projections, and the second corresponds to
attention score computation and value aggregation.

The relative cost of spatial interactions and
linear projections is therefore
\begin{equation}
    \mathcal{R}
    =
    \frac{4N^2d}{8Nd^2}
    =
    \frac{N}{2d}.
    \label{eq:complexity_ratio}
\end{equation}

In shallow stages, large spatial resolutions lead
to a high token count $N$, making pairwise interactions
the primary computational bottleneck. As the encoder
progresses, spatial resolution decreases while the
channel dimension increases, and linear projections
become relatively more expensive.

Motivated by this analysis, SAA compresses the
spatial dimension of key-value interactions, whereas
LRP compresses the intermediate dimension of linear
projections.

\paragraph{Selective Aggregation Attention}

Spatial tokens in crack images may contain redundant
information, particularly in homogeneous regions
and repetitive background textures. Inspired by SAT
\cite{tran2026sat}, SAA constructs a compact
representative sequence through candidate sampling,
center selection, and similarity-weighted aggregation,
as illustrated in Fig.~\ref{fig:emsm}.

Given $X_G=[x_1;\ldots;x_N]$, we define the number
of representative tokens $M$ and candidate tokens $S$ as
\begin{equation}
    M=\max(1,\lfloor\eta N\rfloor),
    \qquad
    S=\min(N,\kappa M),
    \label{eq:representative_budget}
\end{equation}
where $\eta$ is the key-value retention ratio and
$\kappa$ is the candidate multiplier. The input sequence
is divided into $S$ non-overlapping intervals, and one
candidate is deterministically sampled from each interval.

Let $\hat{x}_j$ denote the $j$-th candidate token.
The pairwise cosine distance between candidates is
defined as
\[
    D_{jt}
    =
    1-
    \frac{\hat{x}_j^\top\hat{x}_t}
    {\|\hat{x}_j\|_2\|\hat{x}_t\|_2}.
\]
The local density $\rho_j$ of each candidate is estimated
from its nearest neighbors. After sorting candidates
in descending density order, their isolation scores
are computed as
\[
    \delta_j=
    \begin{cases}
        \displaystyle\max_{t\ne j}D_{jt}, & j=1,\\
        \displaystyle\min_{t<j}D_{jt}, & j>1,
    \end{cases}
\]
where the indices follow the density ordering.
Each candidate is assigned a center score
$\gamma_j=\rho_j\delta_j$.

The $M$ candidates with the highest scores are selected
as cluster centers $\{c_m\}_{m=1}^{M}$. This criterion
favors candidates that exhibit both local
representativeness and separation from other
high-density candidates.

Each original token is assigned to its most similar
center according to cosine similarity:
\[
    a_i=
    \arg\max_{1\leq m\leq M}s_{i,c_m},
    \qquad
    \mathcal{C}_m=\{i\mid a_i=m\},
\]
where $s_{i,c_m}$ denotes the cosine similarity
between $x_i$ and $c_m$.

Rather than directly using the selected centers,
we aggregate all tokens assigned to each cluster:
\begin{equation}
    \begin{aligned}
        w_i &=
        \exp\left(\frac{s_{i,c_m}-1}{\tau}\right),\\
        R_m &=
        \frac{
            \sum_{i\in\mathcal{C}_m}w_ix_i
        }{
            \max\left(
                \sum_{i\in\mathcal{C}_m}w_i,
                \epsilon_w
            \right)
        },
    \end{aligned}
    \label{eq:representative_aggregation}
\end{equation}
where $\tau$ controls the sensitivity of aggregation
weights to feature similarity, and $\epsilon_w$
ensures numerical stability. Center selection and
token assignment are performed without gradient
computation, while similarity weighting and feature
aggregation remain differentiable.

The resulting representative sequence is
\begin{equation}
    R=[R_1;\ldots;R_M]
    \in\mathbb{R}^{M\times d}.
\end{equation}

To preserve the spatial organization required for
pixel-level segmentation, we retain all original
tokens for query generation and use the representative
sequence only for key and value generation:
\begin{equation}
    \begin{aligned}
        Q &= X_GW_Q^\top,\\
        K &= RW_K^\top,\\
        V &= RW_V^\top,
    \end{aligned}
    \label{eq:asymmetric_projection}
\end{equation}
where $Q\in\mathbb{R}^{N\times d}$ and
$K,V\in\mathbb{R}^{M\times d}$.

Consequently, the attention matrix is reduced from
$N\times N$ to $N\times M$, decreasing the spatial
interaction cost from $\mathcal{O}(N^2d)$ to
$\mathcal{O}(NMd)$. Since all query positions are
retained, the attention output preserves the original
spatial resolution.

When SAA is disabled, we set $R=X_G$ and $M=N$.

\paragraph{Low-Rank Projection}

While SAA reduces spatial interaction costs, the
parameter count of the projection matrices remains
unchanged. To reduce projection redundancy in deeper
stages, we factorize the joint QKV projection and
output projection into low-rank matrices:
\begin{equation}
    W_{\mathrm{qkv}}\approx B_qA_q,
    \qquad
    W_o\approx B_oA_o,
    \label{eq:low_rank}
\end{equation}
where $W_{\mathrm{qkv}}\in\mathbb{R}^{3d\times d}$
and $W_o\in\mathbb{R}^{d\times d}$. The factorized
matrices satisfy
\begin{equation}
    \begin{aligned}
        A_q&\in\mathbb{R}^{r_q\times d},
        & B_q&\in\mathbb{R}^{3d\times r_q},\\
        A_o&\in\mathbb{R}^{r_o\times d},
        & B_o&\in\mathbb{R}^{d\times r_o},
    \end{aligned}
\end{equation}
where $r_q$ and $r_o$ are the intermediate
projection ranks.

Specifically, $A_q$ maps input features into a shared
low-dimensional space, while
$B_q=[B_Q;B_K;B_V]$ contains three independent
expansion matrices for query, key, and value
generation. Thus, QKV projections share a common
feature compression matrix while retaining
individual output transformations.

To preserve information from the pretrained
projection weights, the low-rank factors are
initialized using truncated singular value
decomposition (SVD). Given
$W=U_w\Sigma V_w^\top$, its rank-$r$ approximation is
\begin{equation}
    W_r=U_{w,r}\Sigma_rV_{w,r}^\top.
\end{equation}

The corresponding factors are initialized as
\begin{equation}
    A=\Sigma_r^{1/2}V_{w,r}^\top,
    \qquad
    B=U_{w,r}\Sigma_r^{1/2},
    \label{eq:svd_initialization}
\end{equation}
such that $BA=W_r$ at initialization. Both factors
remain trainable, with no intermediate activation
or normalization between them.

Under the general formulation incorporating
representative aggregation, the QKV representations
are computed as
\begin{equation}
    \begin{aligned}
        Q &= (X_GA_q^\top)B_Q^\top,\\
        K &= (RA_q^\top)B_K^\top,\\
        V &= (RA_q^\top)B_V^\top.
    \end{aligned}
    \label{eq:joint_projection}
\end{equation}

The compressed representative features $RA_q^\top$
are computed once and shared by the key and value
projections. When LRP is used without SAA, $R=X_G$,
and the same compressed representation is shared by
all three projections.

The multi-head attention output is then computed as
\begin{equation}
    O=
    \operatorname{Concat}_{h=1}^{n_h}
    \left[
        \operatorname{Softmax}
        \left(
            \frac{Q_hK_h^\top}{\sqrt{d_h}}
        \right)V_h
    \right],
    \label{eq:efficient_attention}
\end{equation}
where $n_h$ is the number of attention heads,
$d_h=d/n_h$, and $Q_h$, $K_h$, and $V_h$ denote
the head-wise representations used in attention.

Finally, the output projection is performed through
a second low-rank transformation:
\begin{equation}
    Y_G'=(OA_o^\top)B_o^\top+b_o.
    \label{eq:output_projection}
\end{equation}

When LRP is disabled, the dense projections in
Eq.~\eqref{eq:asymmetric_projection} are retained,
and the output is computed as
$Y_G'=OW_o^\top+b_o$.
Both configurations produce
$Y_G'\in\mathbb{R}^{N\times d}$, preserving the
original spatial and channel dimensions.

\paragraph{Stage-wise Complexity Optimization}

SAA and LRP address two complementary sources of
computational overhead. Excluding biases, the
parameter count of standard attention projections is
\begin{equation}
    \mathcal{P}_{\mathrm{base}}=4d^2,
\end{equation}
which is reduced by LRP to
\begin{equation}
    \mathcal{P}_{\mathrm{LRP}}
    =4dr_q+2dr_o.
    \label{eq:parameter_complexity}
\end{equation}

When both mechanisms are enabled with distinct query
and representative sequences, the principal
computational cost is
\begin{equation}
    \begin{aligned}
        \mathcal{C}_{\mathrm{joint}}
        ={}&
        \underbrace{2dr_q(2N+3M)}_
        {\mathrm{QKV\ projections}}\\
        &+
        \underbrace{4Ndr_o}_
        {\mathrm{Output\ projection}}\\
        &+
        \underbrace{4NMd}_
        {\mathrm{Token\ interactions}}.
    \end{aligned}
    \label{eq:joint_complexity}
\end{equation}

According to Eq.~\eqref{eq:complexity_ratio},
shallow stages primarily benefit from reducing
spatial interactions, while deeper stages benefit
from reducing projection redundancy.

As illustrated in Fig.~\ref{fig:emsm}, the default
LRFMixer configuration employs SAA in Stages~1--2
with a key-value retention ratio of $\eta=0.06$,
and LRP in Stages~3--4 with projection ranks
$r_q=d/2$ and $r_o=d/4$.

This stage-wise allocation reduces the dominant
computational overhead at different encoder depths
while retaining dense spatial outputs.

The complexity analysis considers the principal
projection and attention operations, excluding
representative construction and other auxiliary
operations. For a fixed retention ratio, SAA reduces
the coefficient of quadratic spatial interaction
complexity rather than its asymptotic order.

\paragraph{Multi-Level Semantic Fusion}

The hierarchical encoder produces four multi-scale
representations $\{F_i\}_{i=1}^{4}$. Following the
Spatial Refinement Multi-Level Feature Fusion (SRF)
module of MixerCSeg \cite{zhao2026mixercseg}, these
features are projected into a common $d_f$-dimensional
space. High-resolution shallow features guide the
refinement of deeper representations, after which
all features are upsampled to the input resolution
and integrated through channel-wise concatenation
and lightweight feature fusion.

The resulting semantic representation is
\begin{equation}
    T=\operatorname{SRF}(F_1,F_2,F_3,F_4)
    \in\mathbb{R}^{d_f\times H\times W}.
    \label{eq:semantic_fusion}
\end{equation}

The pre-ReLU representation $T$ provides multi-scale
semantic guidance for the subsequent frequency-aware
detail enhancement.

\subsection{Semantic-Guided Frequency-Aware Detail Enhancement}
\label{sec:sgfde}

\begin{figure*}[!t]
\centering
\includegraphics[trim={4.00bp 24.85bp 5.00bp 53.00bp},clip,width=0.9\linewidth]{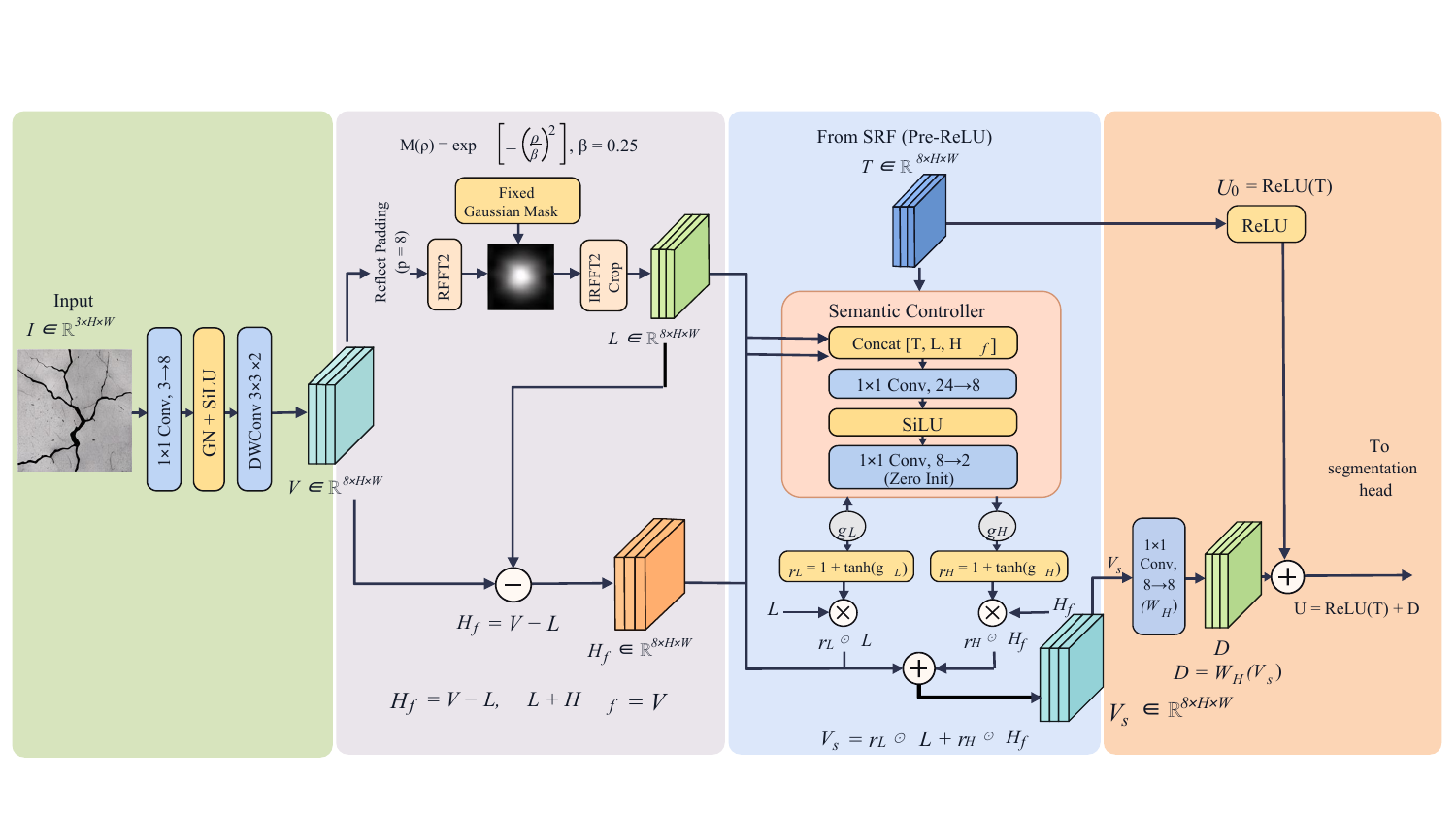}
\caption{Semantic-guided frequency-aware detail enhancement.}
\label{fig:sgfde}
\end{figure*}

Although EMSM captures multi-scale contextual information,
progressive downsampling may weaken the spatial responses
of slender cracks. Subsequent feature fusion and
upsampling restore spatial resolution but cannot
guarantee the recovery of previously lost structural
details. This motivates a complementary detail path
that directly operates at the input resolution.

However, local detail features contain both crack-related
structures and irrelevant background textures.
Indiscriminate detail enhancement may therefore
introduce additional false responses.

To address these issues, we introduce Semantic-Guided
Frequency-Aware Detail Enhancement (SGFDE), which
decomposes full-resolution detail features into
complementary frequency components and adaptively
modulates their contributions under multi-scale semantic
guidance. As illustrated in Fig.~\ref{fig:sgfde},
SGFDE consists of detail extraction, complementary
frequency decomposition, independent modulation,
and residual integration.

\paragraph{Detail Extraction.}

A pointwise convolution maps the RGB input to $d_f$
channels, followed by $n_d$ depthwise convolutional blocks:
\begin{equation}
    \begin{aligned}
        V_0 &= \phi(P_{3\to d_f}(I)),\\
        V_j &= \phi
        \left(
            \operatorname{DWConv}_{3\times3}(V_{j-1})
        \right),
        \quad j=1,\ldots,n_d,
    \end{aligned}
    \label{eq:detail_extraction}
\end{equation}
Here, $P_{a\to b}$ maps $a$ input channels to $b$ output
channels, and $n_d$ is the number of detail blocks.
The transformation
$\phi=\operatorname{SiLU}\circ\operatorname{GN}$
combines group normalization~\cite{wu2018group} with
SiLU activation.
All convolutions preserve spatial resolution, yielding
the full-resolution detail representation
\begin{equation}
    V=V_{n_d}
    \in\mathbb{R}^{d_f\times H\times W}.
\end{equation}

\paragraph{Frequency Decomposition.}

Inspired by frequency-aware crack
segmentation~\cite{joo2026facs}, we decompose $V$ using
a fixed Gaussian low-pass filter.
For frequency coordinates $(f_x,f_y)$, the normalized
radial frequency is defined as
\begin{equation}
    \rho(f_x,f_y)
    =
    \frac{
        \sqrt{f_x^2+f_y^2}
    }{
        \max_{(u,v)\in\Omega}\sqrt{u^2+v^2}
    },
\end{equation}
where $\Omega$ is the discrete frequency grid.
The low-pass frequency response is
\begin{equation}
    M_\beta(f_x,f_y)
    =
    \exp\left[
        -\left(
            \frac{\rho(f_x,f_y)}{\beta}
        \right)^2
    \right],
    \label{eq:gaussian_filter}
\end{equation}
where $\beta$ controls the frequency scale.
Reflection padding of size $p$ is applied before
filtering to alleviate boundary artifacts:
\begin{equation}
    V_p=\operatorname{Pad}_p(V),
\end{equation}
The low-frequency component is obtained by filtering
the padded features and cropping the result to
the original spatial dimensions:
\begin{equation}
    L=
    \operatorname{Crop}
    \left[
        \mathcal{F}^{-1}
        \left(
            \mathcal{F}(V_p)\odot M_\beta
        \right)
    \right],
    \label{eq:low_frequency}
\end{equation}
Here, $\mathcal{F}$ and $\mathcal{F}^{-1}$ denote
the two-dimensional Fourier transform and its inverse.
The high-frequency component is defined by subtraction:
\begin{equation}
    H_f=V-L.
    \label{eq:high_frequency}
\end{equation}
The resulting components satisfy the complementary relation
\begin{equation}
    V=L+H_f,
    \qquad
    L,H_f\in\mathbb{R}^{d_f\times H\times W}.
    \label{eq:complementary_property}
\end{equation}
Here, $L$ captures slowly varying responses, while $H_f$
contains rapidly varying detail and texture responses.
Thus, recombining the two components without modulation
recovers the original detail representation.
Separate normalization is omitted to retain their
relative magnitudes and signed responses.

\paragraph{Independent Modulation.}

A semantic-guided controller generates separate spatial
modulation maps from the concatenated semantic and
frequency features:
\begin{equation}
    C_f=[T;L;H_f]
    \in\mathbb{R}^{3d_f\times H\times W}.
\end{equation}
Two pointwise convolutions transform $C_f$ into
the modulation logits:
\begin{equation}
    [g_L,g_H]
    =
    P_{d_f\to2}
    \left(
        \operatorname{SiLU}
        \left(
            P_{3d_f\to d_f}(C_f)
        \right)
    \right),
    \label{eq:semantic_controller}
\end{equation}
where $g_L,g_H\in\mathbb{R}^{1\times H\times W}$.
The corresponding coefficients and modulated features are
\begin{equation}
    r_L=1+\tanh(g_L),
    \qquad
    r_H=1+\tanh(g_H),
    \label{eq:frequency_coefficients}
\end{equation}
\begin{equation}
    V_m=r_L\odot L+r_H\odot H_f,
    \label{eq:frequency_modulation}
\end{equation}
Each coefficient map is broadcast across channels
and takes values in $(0,2)$.
The coefficients are not constrained to sum to one,
allowing simultaneous enhancement or suppression of
both components.

To separate common scaling from differential frequency
modulation, we define
\begin{equation}
    a=\frac{r_L+r_H}{2},
    \qquad
    b=\frac{r_L-r_H}{2}.
    \label{eq:modulation_reparameterization}
\end{equation}
Using the complementary relation in
Eq.~\eqref{eq:complementary_property}, the modulated
features can be written as
\begin{equation}
    \begin{aligned}
        V_m
        &=(a+b)\odot L+(a-b)\odot H_f\\
        &=a\odot(L+H_f)+b\odot(L-H_f)\\
        &=\underbrace{a\odot V}_
        {\mathrm{Overall\ modulation}}
        +
        \underbrace{b\odot(L-H_f)}_
        {\mathrm{Differential\ modulation}}.
    \end{aligned}
    \label{eq:modulation_analysis}
\end{equation}
The term $a\odot V$ applies a shared spatial gain
to the original detail features.
The term $b\odot(L-H_f)$ adjusts the relative contributions
of the two frequency components.
Setting $b=0$ recovers shared spatial modulation:
\begin{equation}
    V_m=a\odot V.
\end{equation}

The case $a=1$ and $b=0$ recovers the identity mapping
$V_m=V$.
Thus, nonzero $b$ provides frequency selectivity
beyond shared spatial scaling.

\paragraph{Residual Integration.}

Rather than constructing an independent segmentation
representation from local details, SGFDE serves as
a residual correction to the multi-scale semantic
features. This design assigns contextual modeling
to EMSM and complementary structural refinement
to the detail path.

Specifically, the modulated frequency features are
projected into a signed residual, allowing both
positive corrections to structural responses and
negative corrections to potentially irrelevant
responses.

A pointwise convolution converts the modulated detail
features into a residual correction:
\begin{equation}
    D=P_{d_f\to d_f}(V_m).
    \label{eq:detail_residual}
\end{equation}
This correction is added to the activated semantic
representation at the input resolution:
\begin{equation}
    U=\operatorname{ReLU}(T)+D.
    \label{eq:residual_fusion}
\end{equation}
Placing ReLU before the addition preserves signed
detail corrections at the fusion node.
For pre-activation fusion
$U_{\mathrm{pre}}=\operatorname{ReLU}(T+D)$,
the direct derivatives with respect to $D$ differ:
\begin{equation}
    \begin{aligned}
        \frac{\partial U_{\mathrm{pre},i}}
             {\partial D_i}
        &=
        \mathbb{I}(T_i+D_i>0),\\
        \frac{\partial U_i}{\partial D_i}
        &=1,
    \end{aligned}
    \label{eq:residual_gradient}
\end{equation}
Here, $i$ indexes a feature element, and
$\mathbb{I}(\cdot)$ denotes the indicator function.
The derivative of ReLU at zero is omitted
in this comparison.
The detail residual consequently retains an identity
gradient path through the fusion operation.

We zero-initialize the controller's final layer and
the residual output projection, yielding
\begin{equation}
    r_L=r_H=1,
    \qquad
    V_m=V,
    \qquad
    D=0.
\end{equation}
The initial fused representation therefore satisfies
\begin{equation}
    U=\operatorname{ReLU}(T).
\end{equation}
The semantic-path output is preserved at initialization,
after which the detail path learns residual corrections
during training.
The segmentation head maps the fused representation $U$
to pixel-level prediction logits.

\subsection{Training Objective}
\label{sec:loss}

Given the predicted segmentation logits $z$,
the crack probability map is obtained as
\begin{equation}
    \hat{Y}=\operatorname{Sigmoid}(z).
\end{equation}

Following MixerCSeg \cite{zhao2026mixercseg},
the complete architecture is jointly optimized
using binary cross-entropy (BCE) loss and Dice
loss \cite{milletari2016vnet}:
\begin{equation}
    \mathcal{L}
    =
    \lambda_{\mathrm{BCE}}\mathcal{L}_{\mathrm{BCE}}
    +
    \lambda_{\mathrm{Dice}}\mathcal{L}_{\mathrm{Dice}},
    \label{eq:training_objective}
\end{equation}
where $\lambda_{\mathrm{BCE}}$ and
$\lambda_{\mathrm{Dice}}$ control the contributions
of the two loss functions.

The BCE loss provides pixel-wise classification
supervision, while the Dice loss encourages
region-level overlap between the predicted and
ground-truth crack masks. All trainable components
are jointly optimized through the segmentation
objective.

\section{Experiments and Analyses}

\label{sec:experiments}

\raggedbottom

\subsection{Datasets}

\label{subsec:datasets}

The DeepCrack~\cite{liu2019deepcrack} dataset consists of 537 pixel-level annotated crack images
collected from concrete and asphalt surfaces across various scenes, each with a resolution of
$544\times384$ pixels. The dataset contains cracks ranging from 1 to 180 pixels in width, with
considerable variations in scale, texture, and contrast. Complex background textures and
low-contrast cracks pose challenges to accurate crack segmentation.
We use the 527-sample version released
with MixerCSeg~\cite{zhao2026mixercseg}, comprising 368 training,
53 validation, and 106 test samples. This release contains
ten image--mask pairing inconsistencies, involving eight
training and two validation samples.

The Crack500~\cite{yang2020crack500} dataset consists of 500 high-resolution road images
($2000\times1500$ pixels) captured using handheld mobile devices on the Temple University campus,
each provided with pixel-level crack annotations. Each image is divided into 16 non-overlapping
regions, and those containing more than 1000 crack pixels are retained, yielding a total of 3368
annotated image patches. The dataset features diverse crack morphologies and complex pavement
backgrounds, posing challenges to crack structure extraction and background interference
suppression. For our experiments, 2357 image patches are used for training, 336 for validation,
and 675 for testing.

The CrackMap~\cite{katsamenis2023crackmap} dataset is collected using a GoPro HERO9 Black camera
mounted on a road inspection vehicle, with an original image resolution of $5184\times3888$
pixels. The dataset consists of 120 image patches of $256\times256$ pixels with pixel-level crack
annotations verified by professional engineers. The similarity between fine cracks and
surrounding pavement textures increases the difficulty of accurate segmentation. For our
experiments, 84 image patches are used for training, 12 for validation, and 24 for testing.

The PaveCrack1300~\cite{liang2026pavecrack} dataset is designed for UAV-based pavement crack
segmentation. The images are captured using a DJI Mini 4 Pro at Shenyang Jianzhu University and
its surrounding road network in Shenyang, China. The original images are orthorectified and
divided into non-overlapping patches of $512\times512$ pixels with pixel-level crack annotations.
The dataset consists of 1300 image patches with a crack pixel proportion of at least 4\% and an
average crack pixel proportion of 10.80\%. Variations in crack scales and complex pavement
backgrounds in aerial imagery pose challenges to accurate segmentation. For our experiments, 910
image patches are used for training, 130 for validation, and 260 for testing.

\begin{table*}[!t]
\centering
\begin{minipage}{.92\textwidth}
\datasetcaptionstyle
\caption{Quantitative crack segmentation results on DeepCrack~\cite{liu2019deepcrack}.}
\label{tab:deepcrack-results}
\fontsize{7.9pt}{9pt}\selectfont
\setlength{\tabcolsep}{2.2pt}
\renewcommand{\arraystretch}{1.01}
\begin{tabular*}{\linewidth}{@{\extracolsep{\fill}}lrrrrrrr@{}}
\toprule
Method & mIoU (\%)$\uparrow$ & ODS (\%)$\uparrow$ & OIS (\%)$\uparrow$ & F1 (\%)$\uparrow$ &
GFLOPs$\downarrow$ & Params (M)$\downarrow$ & Memory (MiB)$\downarrow$ \\
\midrule
RestorMixer~\cite{gu2025restormixer} & 82.36 & 89.42 & 91.01 & 79.90 & 203.31 & 3.20 & 4475 \\
MambaVision~\cite{hatamizadeh2025mambavision} & 91.06 & 87.57 & 87.76 & 90.61 & 488.08 & 61.67 & 4162 \\
CrackMamba~\cite{zuo2024crackmamba} & 91.20 & 90.04 & 91.35 & 90.79 & \underline{31.79} & \textbf{1.63} & 3570 \\
SCSegamba~\cite{liu2025scsegamba} & 91.36 & 89.68 & 90.04 & 90.96 & 39.50 & 3.05 & 2177 \\
DeepCrackAT~\cite{lin2023deepcrackat} & 91.36 & \underline{90.51} & \underline{92.00} & 90.99 & 747.91 & 13.33 & 12179 \\
MixerCSeg~\cite{zhao2026mixercseg} & 91.80 & 90.43 & 91.31 & 91.47 & 83.20 & 2.54 & \underline{1230} \\
CT-CrackSeg~\cite{tao2023ctcrackseg} & \underline{92.01} & 89.07 & 89.34 & \underline{91.68} & 465.32 & 22.88 & 11206 \\
\textbf{LRFMixer} & \textbf{93.72} & \textbf{92.45} & \textbf{93.04} & \textbf{93.58} & \textbf{8.94} & \underline{2.05} & \textbf{1228} \\
\bottomrule
\end{tabular*}
\end{minipage}
\par\smallskip
\begin{minipage}{.92\textwidth}
\datasetcaptionstyle
\caption{Quantitative crack segmentation results on Crack500~\cite{yang2020crack500}.}
\label{tab:crack500-results}
\fontsize{7.9pt}{9pt}\selectfont
\setlength{\tabcolsep}{2.2pt}
\renewcommand{\arraystretch}{1.01}
\begin{tabular*}{\linewidth}{@{\extracolsep{\fill}}lrrrrrrr@{}}
\toprule
Method & mIoU (\%)$\uparrow$ & ODS (\%)$\uparrow$ & OIS (\%)$\uparrow$ & F1 (\%)$\uparrow$ &
GFLOPs$\downarrow$ & Params (M)$\downarrow$ & Memory (MiB)$\downarrow$ \\
\midrule
RestorMixer~\cite{gu2025restormixer} & 62.51 & 60.90 & 68.30 & 51.11 & 203.31 & 3.20 & 4475 \\
MambaVision~\cite{hatamizadeh2025mambavision} & 60.31 & 54.45 & 62.21 & 47.28 & 488.08 & 61.67 & 4162 \\
CrackMamba~\cite{zuo2024crackmamba} & 61.61 & 48.06 & 53.19 & 47.86 & \underline{31.79} & \textbf{1.63} & 3570 \\
SCSegamba~\cite{liu2025scsegamba} & 79.04 & 70.41 & 71.86 & 75.89 & 39.50 & 3.05 & 2177 \\
DeepCrackAT~\cite{lin2023deepcrackat} & 77.48 & 66.39 & 68.92 & 73.74 & 747.91 & 13.33 & 12179 \\
MixerCSeg~\cite{zhao2026mixercseg} & \underline{80.09} & \underline{73.13} & \underline{75.00} & \underline{77.41} & 83.20 & 2.54 & \underline{1230} \\
CT-CrackSeg~\cite{tao2023ctcrackseg} & 69.40 & 54.75 & 57.29 & 60.44 & 465.32 & 22.88 & 11206 \\
\textbf{LRFMixer} & \textbf{80.72} & \textbf{73.89} & \textbf{75.42} & \textbf{78.23} & \textbf{8.94} & \underline{2.02} & \textbf{1228} \\
\bottomrule
\end{tabular*}
\end{minipage}
\par\smallskip
\begin{minipage}{.92\textwidth}
\datasetcaptionstyle
\caption{Quantitative crack segmentation results on CrackMap~\cite{katsamenis2023crackmap}.}
\label{tab:crackmap-results}
\fontsize{7.9pt}{9pt}\selectfont
\setlength{\tabcolsep}{2.2pt}
\renewcommand{\arraystretch}{1.01}
\begin{tabular*}{\linewidth}{@{\extracolsep{\fill}}lrrrrrrr@{}}
\toprule
Method & mIoU (\%)$\uparrow$ & ODS (\%)$\uparrow$ & OIS (\%)$\uparrow$ & F1 (\%)$\uparrow$ &
GFLOPs$\downarrow$ & Params (M)$\downarrow$ & Memory (MiB)$\downarrow$ \\
\midrule
RestorMixer~\cite{gu2025restormixer} & 72.21 & 65.71 & 71.14 & 63.93 & 203.31 & 3.20 & 4475 \\
MambaVision~\cite{hatamizadeh2025mambavision} & 72.59 & 62.79 & 66.12 & 64.32 & 488.08 & 61.67 & 4162 \\
CrackMamba~\cite{zuo2024crackmamba} & 71.71 & 59.69 & 61.34 & 62.72 & \underline{31.79} & \textbf{1.63} & 3570 \\
SCSegamba~\cite{liu2025scsegamba} & \underline{80.23} & \underline{78.55} & \underline{79.83} & \underline{76.69} & 39.50 & 3.05 & 2177 \\
DeepCrackAT~\cite{lin2023deepcrackat} & 76.24 & 68.54 & 70.89 & 70.43 & 747.91 & 13.33 & 12179 \\
MixerCSeg~\cite{zhao2026mixercseg} & 79.38 & 77.70 & 78.92 & 75.45 & 83.20 & 2.54 & \underline{1230} \\
CT-CrackSeg~\cite{tao2023ctcrackseg} & 71.63 & 63.99 & 68.85 & 62.77 & 465.32 & 22.88 & 11206 \\
\textbf{LRFMixer} & \textbf{82.11} & \textbf{79.35} & \textbf{80.19} & \textbf{79.23} & \textbf{8.94} & \underline{2.05} & \textbf{1228} \\
\bottomrule
\end{tabular*}
\end{minipage}
\par\smallskip
\begin{minipage}{.92\textwidth}
\datasetcaptionstyle
\caption{Quantitative crack segmentation results on PaveCrack1300~\cite{liang2026pavecrack}.}
\label{tab:pavecrack1300-results}
\fontsize{7.9pt}{9pt}\selectfont
\setlength{\tabcolsep}{2.2pt}
\renewcommand{\arraystretch}{1.01}
\begin{tabular*}{\linewidth}{@{\extracolsep{\fill}}lrrrrrrr@{}}
\toprule
Method & mIoU (\%)$\uparrow$ & ODS (\%)$\uparrow$ & OIS (\%)$\uparrow$ & F1 (\%)$\uparrow$ &
GFLOPs$\downarrow$ & Params (M)$\downarrow$ & Memory (MiB)$\downarrow$ \\
\midrule
RestorMixer~\cite{gu2025restormixer} & 65.74 & 57.76 & 61.07 & 58.42 & 203.31 & 3.20 & 4475 \\
MambaVision~\cite{hatamizadeh2025mambavision} & 64.73 & 55.95 & 59.89 & 57.35 & 488.08 & 61.67 & 4162 \\
CrackMamba~\cite{zuo2024crackmamba} & 62.58 & 50.33 & 51.86 & 51.54 & \underline{31.79} & \textbf{1.63} & 3570 \\
SCSegamba~\cite{liu2025scsegamba} & 80.20 & 78.16 & \underline{79.61} & 79.30 & 39.50 & 3.05 & 2177 \\
DeepCrackAT~\cite{lin2023deepcrackat} & 71.13 & 62.33 & 62.53 & 66.03 & 747.91 & 13.33 & 12179 \\
MixerCSeg~\cite{zhao2026mixercseg} & \underline{81.13} & \underline{78.56} & 78.84 & \underline{80.21} & 83.20 & 2.54 & \underline{1230} \\
CT-CrackSeg~\cite{tao2023ctcrackseg} & 77.00 & 75.00 & 77.31 & 75.67 & 465.32 & 22.88 & 11206 \\
\textbf{LRFMixer} & \textbf{82.18} & \textbf{79.73} & \textbf{79.90} & \textbf{81.44} & \textbf{8.94} & \underline{2.02} & \textbf{1228} \\
\bottomrule
\end{tabular*}
\end{minipage}
\end{table*}

\subsection{Implementation Details}

\label{subsec:implementation}

All experiments are conducted on a single NVIDIA GeForce RTX 4090 GPU. LRFMixer is trained for 50
epochs with a batch size of 8 using the AdamW optimizer \cite{loshchilov2019adamw}.
The initial learning rate and weight
decay are set to $5\times10^{-4}$ and 0.01, respectively. A learning rate warm-up strategy
followed by cosine annealing is employed during training. All input images are resized to
$512\times512$ pixels. The training objective combines binary cross-entropy (BCE) loss and Dice
loss with a weight ratio of 1:5. Regarding hyperparameter settings, the number of orientation
bins $n$ is set to 180 for the DeepCrack and CrackMap datasets. In contrast, considering the
interference caused by background noise in the Crack500 and PaveCrack1300 datasets, a coarser
directional partition is adopted by setting $n$ to 36.

\subsection{Evaluation Metrics}

\label{subsec:metrics}

To comprehensively evaluate crack segmentation performance, we adopt the mean intersection over
union (mIoU), F1-score, optimal dataset scale (ODS), and optimal image scale (OIS) as evaluation
metrics. The mIoU and F1-score are calculated using a fixed probability threshold of 0.5.
ODS and OIS follow the dataset-level and image-level threshold-selection convention used in
contour evaluation \cite{arbelaez2011contours,xie2015hed}. ODS adopts a single optimal threshold
across the entire test set, whereas OIS determines an optimal threshold independently for each
test image. In this study, both scores use image-averaged pixel F1 values, as defined below:

\begin{align}
\mathrm{mIoU} &= \frac{1}{2}\left(
\frac{\mathrm{TP}}{\mathrm{TP}+\mathrm{FP}+\mathrm{FN}}+
\frac{\mathrm{TN}}{\mathrm{TN}+\mathrm{FP}+\mathrm{FN}}\right),
\label{eq:experiments-miou}\\
\mathrm{F1} &= \frac{2\mathrm{TP}}{2\mathrm{TP}+\mathrm{FP}+\mathrm{FN}},
\label{eq:experiments-f1}\\
\mathrm{ODS} &= \max_{t\in\mathcal{T}}\frac{1}{N}\sum_{i=1}^{N} F_i(t),
\label{eq:experiments-ods}\\
\mathrm{OIS} &= \frac{1}{N}\sum_{i=1}^{N}\max_{t\in\mathcal{T}} F_i(t).
\label{eq:experiments-ois}
\end{align}

\enlargethispage{-3\baselineskip}
where TP, FP, FN, and TN denote the numbers of true-positive, false-positive, false-negative, and
true-negative pixels accumulated over the entire test set, respectively. The mIoU measures the
average intersection over union of the crack and background classes, while the F1-score provides
a comprehensive measure of precision and recall for the crack class. $F_i(t)$ denotes the
F1-score of the $i$-th test image at threshold t, and $N$ represents the total number of test
images. For ODS and OIS, threshold searching is performed on normalized grayscale score maps
using the threshold set $\mathcal{T}=\{0,0.01,\ldots,0.99\}$.

\subsection{Comparison With State-of-the-Art Methods}

\label{subsec:comparison}

To validate the effectiveness of our proposed LRFMixer, we conduct a comprehensive comparison
against seven state-of-the-art methods for image processing and crack segmentation, including
RestorMixer~\cite{gu2025restormixer}, MambaVision~\cite{hatamizadeh2025mambavision},
CrackMamba~\cite{zuo2024crackmamba}, SCSegamba~\cite{liu2025scsegamba},
DeepCrackAT~\cite{lin2023deepcrackat}, MixerCSeg~\cite{zhao2026mixercseg}, and
CT-CrackSeg~\cite{tao2023ctcrackseg}. The evaluation is performed on four crack segmentation
datasets: DeepCrack, Crack500, CrackMap, and PaveCrack1300. To ensure consistent experimental
settings, all comparative models are trained for 50 epochs with an input size of $512\times512$
pixels. As shown in Tables~\ref{tab:deepcrack-results}--\ref{tab:pavecrack1300-results}, LRFMixer achieves the best performance across all
segmentation metrics on the four datasets.

\textbf{Quantitative Evaluation.}
LRFMixer achieved the highest mIoU, ODS, OIS, and F1 scores
on all four datasets
(Tables~\ref{tab:deepcrack-results}--\ref{tab:pavecrack1300-results}).
Compared with the best competing score for each metric
and dataset, LRFMixer improved mIoU by 1.71, 0.63,
1.88, and 1.05 percentage points on DeepCrack, Crack500,
CrackMap, and PaveCrack1300, respectively.
The corresponding F1 gains were 1.90, 0.82, 2.54,
and 1.23 percentage points. On DeepCrack, LRFMixer
also exceeded DeepCrackAT by 1.94 and 1.04 percentage points
in ODS and OIS, respectively.

Compared with MixerCSeg, LRFMixer improved mIoU by 1.92,
0.63, 2.73, and 1.05 percentage points on DeepCrack,
Crack500, CrackMap, and PaveCrack1300, respectively.
CrackMap showed the largest mIoU gain, from 79.38\%
to 82.11\%. F1 on this dataset increased from 75.45\%
to 79.23\%, a gain of 3.78 percentage points.
Section~\ref{subsec:ablation} examines the contributions
of the individual components through sequential ablation.

\textbf{Computational Efficiency.} The last three columns of Tables~\ref{tab:deepcrack-results}--\ref{tab:pavecrack1300-results}
report the computational cost, parameter count, and GPU memory usage of each method. LRFMixer
requires only 2.05 M parameters and 8.94 GFLOPs, with a GPU memory usage of 1228 MiB.

Compared
with SCSegamba, which is specifically designed for lightweight crack segmentation, LRFMixer
reduces the parameter count and computational cost by 32.79\% and 77.37\%, respectively, while
achieving a memory reduction of 949 MiB. Although CrackMamba contains fewer parameters, LRFMixer
reduces the computational cost by 71.88\% while consistently achieving better segmentation
performance across all four datasets.

Moreover, compared with existing hybrid architectures such as MambaVision and RestorMixer,
LRFMixer requires considerably fewer computational resources. Relative to the baseline model
MixerCSeg, LRFMixer reduces the parameter count and computational cost by 19.29\% and 89.25\%,
respectively. These reductions are primarily attributed to the proposed stage-wise efficient
global feature interaction strategy. Specifically, SAA aggregates representative key-value
features to reduce the attention computation associated with high-resolution features in shallow
encoder stages, while LRP reduces parameter redundancy in wide linear projections through
low-rank factorization in deeper stages. By targeting the dominant sources of computational
overhead at different encoder stages, the two mechanisms reduce model complexity while preserving
dense spatial outputs. These results demonstrate that LRFMixer achieves a favorable balance
between segmentation accuracy and computational efficiency, indicating its potential for
large-scale pavement crack segmentation.

\twocolumn[{\begin{resultdisplay}{figure}
\centering
\begin{minipage}{.92\textwidth}
\centering
\includegraphics[width=\linewidth,trim={0 11.661bp 0 0},clip]{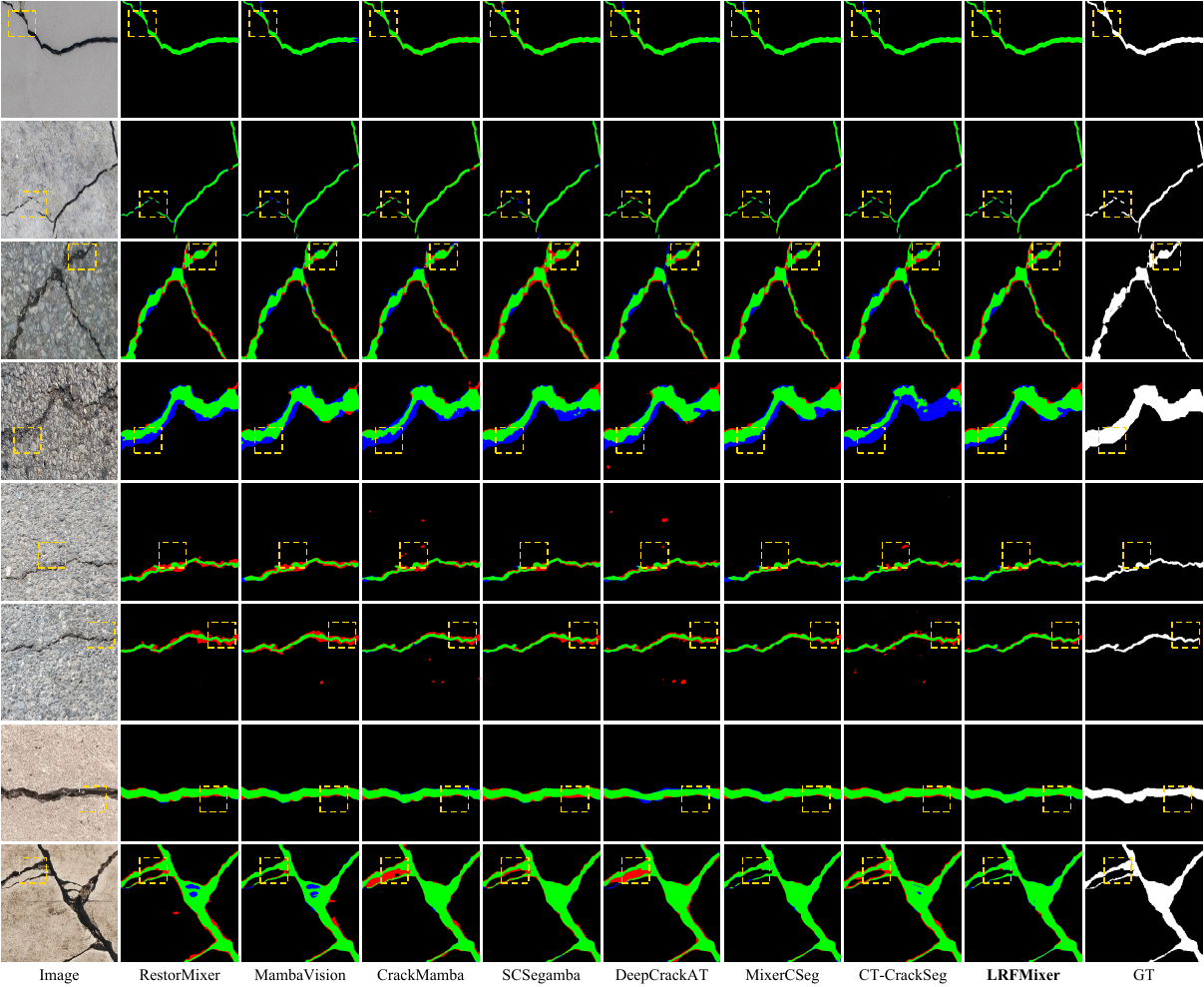}
\par\nobreak\vskip2pt
\comparisonlabels
\end{minipage}
\renewcommand{\figurename}{Fig.}
\caption{Segmentation error maps. From top to bottom, each pair of rows shows samples from DeepCrack, Crack500, CrackMap, and PaveCrack1300, respectively. Green marks correctly detected crack pixels, blue marks missed crack pixels, and red marks false positives. Black denotes correctly classified background.}
\label{fig:qualitative-errors}
\end{resultdisplay}\medskip}]
\begin{table*}[t]
\centering
\begin{minipage}{.92\textwidth}
\datasetcaptionstyle
\caption{Component ablation on DeepCrack.}
\label{tab:ablation-deepcrack}
\footnotesize
\setlength{\tabcolsep}{2.2pt}
\renewcommand{\arraystretch}{1.06}
\begin{tabular*}{\linewidth}{@{\extracolsep{\fill}}cccrrrrrr@{}}
\toprule
\multicolumn{3}{c}{Components} & \multicolumn{2}{c}{Complexity} & \multicolumn{4}{c}{DeepCrack} \\
\cmidrule(lr){1-3}\cmidrule(lr){4-5}\cmidrule(lr){6-9}
SGFDE & LRP & SAA & \shortstack{FLOPs\\(G)} & \shortstack{Params\\(M)} & mIoU (\%) & ODS (\%) & OIS (\%) & F1 (\%) \\
\midrule
 &  &  & \underline{83.20} & \underline{2.54} & 91.80 & 90.43 & 91.31 & 91.47 \\
$\checkmark$ &  &  & 83.73 & \underline{2.54} & \underline{93.60} & \underline{92.39} & \underline{93.02} & \underline{93.46} \\
$\checkmark$ & $\checkmark$ &  & 83.33 & \textbf{2.05} & 93.54 & 92.31 & \textbf{93.04} & 93.39 \\
$\checkmark$ & $\checkmark$ & $\checkmark$ & \textbf{8.94} & \textbf{2.05} & \textbf{93.72} & \textbf{92.45} & \textbf{93.04} & \textbf{93.58} \\
\bottomrule
\end{tabular*}
\end{minipage}
\par\vspace{12pt}
\begin{minipage}{.92\textwidth}
\datasetcaptionstyle
\caption{Component ablation on CrackMap.}
\label{tab:ablation-crackmap}
\footnotesize
\setlength{\tabcolsep}{2.2pt}
\renewcommand{\arraystretch}{1.06}
\begin{tabular*}{\linewidth}{@{\extracolsep{\fill}}cccrrrrrr@{}}
\toprule
\multicolumn{3}{c}{Components} & \multicolumn{2}{c}{Complexity} & \multicolumn{4}{c}{CrackMap} \\
\cmidrule(lr){1-3}\cmidrule(lr){4-5}\cmidrule(lr){6-9}
SGFDE & LRP & SAA & \shortstack{FLOPs\\(G)} & \shortstack{Params\\(M)} & mIoU (\%) & ODS (\%) & OIS (\%) & F1 (\%) \\
\midrule
 &  &  & \underline{83.20} & \underline{2.54} & 79.38 & 77.70 & 78.92 & 75.45 \\
$\checkmark$ &  &  & 83.73 & \underline{2.54} & \underline{82.04} & \underline{79.25} & \underline{80.08} & \underline{79.13} \\
$\checkmark$ & $\checkmark$ &  & 83.33 & \textbf{2.05} & 81.74 & 78.95 & 79.88 & 78.72 \\
$\checkmark$ & $\checkmark$ & $\checkmark$ & \textbf{8.94} & \textbf{2.05} & \textbf{82.11} & \textbf{79.35} & \textbf{80.19} & \textbf{79.23} \\
\bottomrule
\end{tabular*}
\end{minipage}
\end{table*}

\textbf{Qualitative Evaluation.} To further evaluate the capability of LRFMixer in representing
fine-grained crack structures, we select representative crack images with diverse scales,
morphologies, and background textures for qualitative analysis. As shown in
Fig.~\ref{fig:qualitative-errors}, in the first and second rows, where fine cracks are surrounded
by complex pavement textures, several competing methods exhibit background false positives or
inaccurate boundary localization, whereas LRFMixer produces segmentation results that are more
consistent with the ground truth. For cracks with complex intersections and multiple branches in
the third and eighth rows, LRFMixer better preserves the primary crack structures and local
branches. Furthermore, the results in the sixth row demonstrate that LRFMixer maintains
structural continuity and accurate boundary localization when dealing with slender and curved
cracks.

\subsection{Ablation Study}

\label{subsec:ablation}

\textbf{Component Ablation.}
We sequentially added SGFDE, LRP, and SAA to MixerCSeg
on DeepCrack and CrackMap
(Tables~\ref{tab:ablation-deepcrack}
and~\ref{tab:ablation-crackmap}).

Adding SGFDE increased mIoU by 1.80 percentage points
on DeepCrack and 2.66 points on CrackMap.
The corresponding F1 gains were 1.99 and 3.68 percentage
points, respectively. These gains required 488 additional
learnable parameters and an increase of 0.53 GFLOPs.

Adding LRP to the SGFDE-equipped model reduced the
parameter count from 2.54 M to 2.05 M, a reduction
of 19.29\%. The corresponding mIoU decreases were
0.06 percentage points on DeepCrack and 0.30 points
on CrackMap.

Adding SAA
reduced the computational cost from 83.33 to 8.94 GFLOPs.
mIoU increased by 0.18 and 0.37 percentage points on
DeepCrack and CrackMap, respectively. The corresponding
F1 gains were 0.19 and 0.51 percentage points.

The complete model achieved mIoU scores of 93.72\%
on DeepCrack and 82.11\% on CrackMap, with corresponding
F1 scores of 93.58\% and 79.23\%.
Within this ablation sequence, SGFDE produced the largest
mIoU gain, LRP reduced the parameter count, and SAA
reduced computational cost while improving mIoU and F1.

\textbf{Hyperparameter Analysis.} To validate the adopted hyperparameter settings, we
investigate the effects of the Gaussian frequency scale $\beta$, the key-value retention ratio
$\eta$, the number of stacked detail extraction blocks $n_d$, and the last encoder stage using
SAA, denoted by $s_{\max}$, as shown in Table~\ref{tab:rf28-hyperparameters}.
Here, $s_{\max}$ specifies that SAA is used in Stages 1 through $s_{\max}$.
Setting $\beta$ to 0.25 achieves the best
segmentation performance on both datasets, indicating the effectiveness of an appropriate
frequency decomposition. Increasing $\eta$ from 1.5\% to 6\% improves mIoU and F1-score by 0.18
and 0.24 percentage points on CrackMap, respectively, suggesting that excessive aggregation may
lead to information loss. Regarding the number of detail extraction blocks, $n_d = 2$ yields the
best results, while further increasing $n_d$ leads to performance degradation. Moreover,
incorporating SAA into Stages 1--2 achieves better mIoU and F1-score than the other stage
configurations. Based on these results, we set $\beta$, $\eta$, $n_d$, and $s_{\max}$ to 0.25, 6\%, 2, and 2,
respectively, and employ SAA in Stages 1--2 and LRP in Stages 3--4.

\begin{table}[!htb]
\centering
\caption{Hyperparameter Analysis on DeepCrack and CrackMap}
\label{tab:rf28-hyperparameters}
\scriptsize
\setlength{\tabcolsep}{1.1pt}
\renewcommand{\arraystretch}{1.0}
\setlength{\aboverulesep}{0.65pt}
\setlength{\belowrulesep}{0.65pt}
\begin{tabular*}{\linewidth}{@{\extracolsep{\fill}}ccccccccc@{}}
\toprule
 & \multicolumn{4}{c}{DeepCrack} & \multicolumn{4}{c@{}}{CrackMap} \\
\cmidrule(lr){2-5}\cmidrule(lr){6-9}
Value & \shortstack{mIoU\\(\%)} & \shortstack{ODS\\(\%)} & \shortstack{OIS\\(\%)} & \shortstack{F1\\(\%)} & \shortstack{mIoU\\(\%)} & \shortstack{ODS\\(\%)} & \shortstack{OIS\\(\%)} & \shortstack{F1\\(\%)} \\
\midrule
\multicolumn{9}{c}{$\beta=0.25,\ \eta=0.06,\ n_d=2,\ s_{\max}=2$} \\
\midrule
- & \textbf{93.72} & \underline{92.45} & 93.04 & \textbf{93.58} & \textbf{82.11} & \textbf{79.35} & \textbf{80.19} & \textbf{79.23} \\
\midrule
\multicolumn{9}{c}{\textbf{Gaussian frequency scale $\beta$}} \\
\midrule
0.125 & 93.57 & 92.30 & 92.91 & 93.42 & 81.97 & 79.15 & \underline{80.11} & 79.05 \\
0.50 & 93.68 & 92.40 & 92.96 & 93.54 & 81.72 & 79.01 & 79.93 & 78.70 \\
\midrule
\multicolumn{9}{c}{\textbf{SAA key-value retention ratio $\eta$}} \\
\midrule
1.5\% & \textbf{93.72} & \textbf{92.47} & \underline{93.07} & \textbf{93.58} & 81.93 & 79.19 & 80.05 & 78.99 \\
3\% & 93.67 & 92.43 & 93.04 & 93.53 & 81.79 & 79.04 & 79.96 & 78.80 \\
\midrule
\multicolumn{9}{c}{\textbf{Number of stacked detail blocks $n_d$}} \\
\midrule
1 & 93.62 & 92.34 & 92.89 & 93.47 & \underline{82.00} & \underline{79.24} & 80.06 & \underline{79.09} \\
3 & 93.62 & 92.34 & 92.92 & 93.48 & 81.38 & 78.35 & 79.61 & 78.24 \\
\midrule
\multicolumn{9}{c}{\textbf{Last encoder stage using SAA $s_{\max}$ }} \\
\midrule
1 & 93.62 & 92.39 & 93.05 & 93.48 & 81.56 & 78.67 & 79.71 & 78.48 \\
3 & \underline{93.69} & \textbf{92.47} & 93.04 & \underline{93.55} & 81.88 & 79.13 & 79.95 & 78.91 \\
4 & 93.59 & 92.38 & \textbf{93.09} & 93.45 & 81.82 & 79.02 & 79.92 & 78.83 \\
\bottomrule
\end{tabular*}
\end{table}

\begin{figure*}[t]
\centering
\begin{minipage}{.82\textwidth}
\centering
\includegraphics[width=\linewidth,trim={0 12.782bp 0 0},clip]{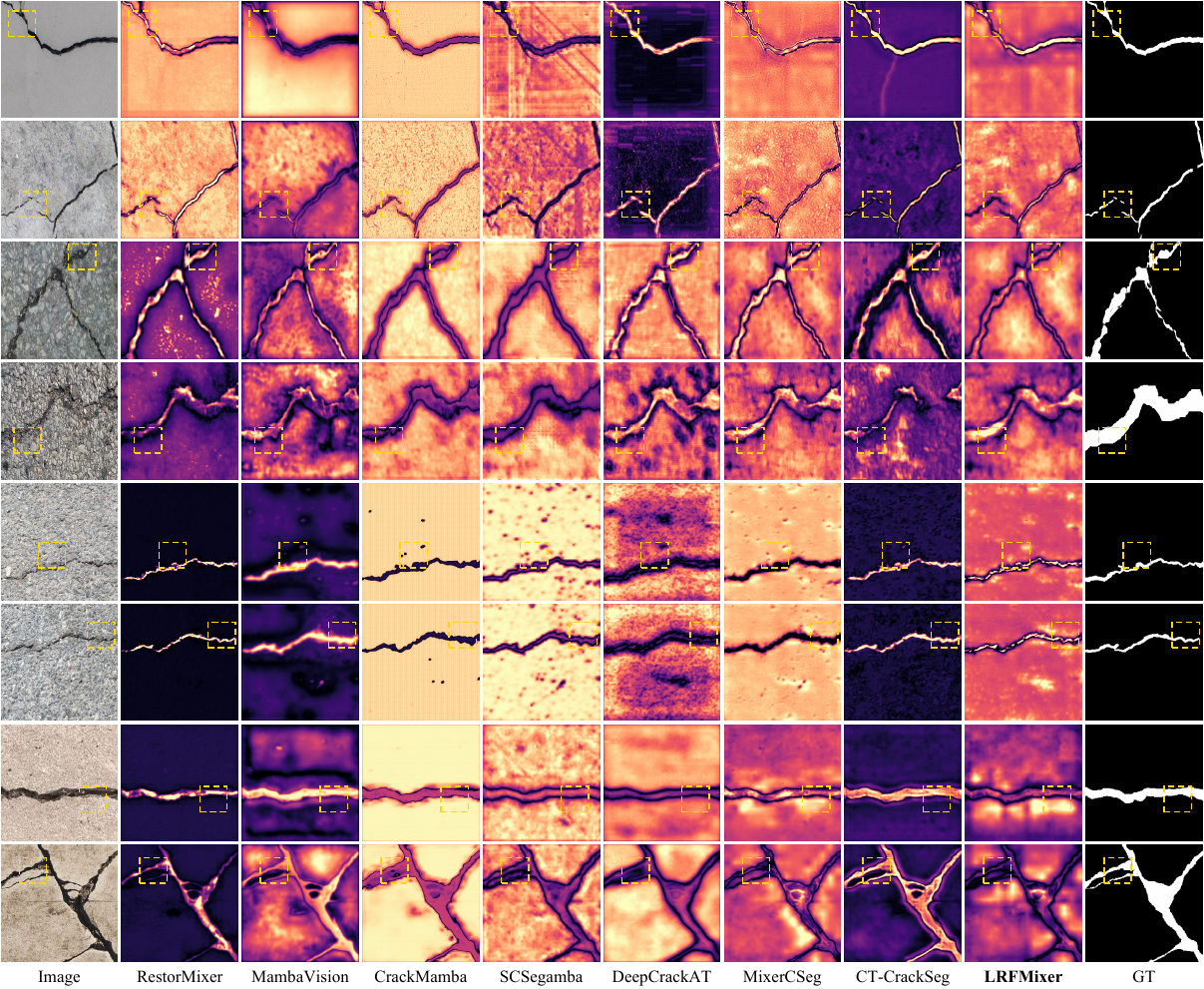}
\par\nobreak\vskip2pt
\comparisonlabels
\end{minipage}
\renewcommand{\figurename}{Fig.}
\caption{Color shows the root mean square across feature channels at each pixel. For each model and dataset, the two samples share a color scale spanning the 1st to 99th percentiles.}
\label{fig:qualitative-features}
\end{figure*}

Fig.~\ref{fig:qualitative-features} further illustrates the feature responses of the segmentation
heads of different models on the same samples. Several competing methods exhibit diffuse
responses in regions adjacent to cracks or are affected by complex background textures. In
contrast, the spatial distribution of the feature responses generated by LRFMixer is more
consistent with crack contours and branching structures. These observations are consistent with
the design objective of SGFDE, which preserves fine-grained spatial information through
full-resolution feature extraction and selectively regulates the contributions of different
frequency components under the guidance of multi-scale semantic features. Together with the component ablation results in Section~\ref{subsec:ablation}, these qualitative observations further highlight the importance of
integrating semantic information and local structural details for accurate crack segmentation.

\section{Conclusion}
\label{sec:conclusion}

In this study, we proposed LRFMixer, an efficient dual-path network for
crack segmentation that addresses the computational overhead of global
contextual modeling and the preservation of fine-grained crack details. The
EMSM path employs stage-wise attention compression to reduce spatial
interaction costs and projection redundancy, while the SGFDE path
independently modulates complementary frequency components under multiscale
semantic guidance to enhance full-resolution detail representations.
Experimental results on DeepCrack, Crack500, CrackMap, and PaveCrack1300
demonstrate the effectiveness of LRFMixer, achieving mIoU scores of 93.72\%,
80.72\%, 82.11\%, and 82.18\%, respectively. Ablation studies further
demonstrate the complementary roles of the proposed components in improving
segmentation accuracy and reducing model complexity. With only 2.05 million
parameters and 8.94 GFLOPs,
LRFMixer achieves a favorable balance between segmentation accuracy and
computational efficiency, demonstrating its potential for automated
infrastructure inspection and large-scale pavement crack assessment. Future
work will investigate adaptive frequency decomposition and hardware-aware
optimization to further improve the generalization and deployment efficiency
of LRFMixer under diverse real-world inspection conditions.

\section*{Acknowledgements}

We are grateful for resources from the High Performance Computing Platform of Xiangtan University.

\begingroup
\interlinepenalty=10000
\renewcommand{\bibfont}{\small}
\setlength{\bibsep}{1.5pt}
\bibliographystyle{elsarticle-num}
\bibliography{references}
\endgroup

\end{document}